# MARSAD: A Multilingual NLP Workbench for Traceable and Reproducible Research

Wajdi Zaghouani[1], Md. Rafiul Biswas[2], Abir Sidilemine[1], Mabrouka Bessghaier[1]
[1]Northwestern University in Qatar [2]Hamad Bin Khalifa University, Qatar
{wajdi.zaghouani, abir.sidilemine, mabrouka.bessghaier}@northwestern.edu
mbiswas@hbku.edu.qa

## Abstract

A typical text classification study moves through several tools: a corpus is chosen and described in one, labelled in a second, modelled in a third and written up in a fourth. Each hand-over is a chance for a silent error, such as a prediction file joined to the wrong labels, a table that predates a label correction, or Arabic text that was normalised on the way. MARSAD is a multilingual web workbench, with particular depth for Arabic, that keeps these steps in one system: corpus discovery, 170 browser-side analyses, collaborative annotation and classifier benchmarking. This paper describes the system and its traceability layer: run records with hashes, a history of every label revision with replay of any past state, and a standalone verifier that recomputes a results table from labels and predictions. We evaluate correctness against independent reference implementations and hand-checked fixtures, plant 14 known faults in an experiment, run the same checks on real test sets in Arabic, English, French and code-mixed Hindi (560 faults on the models’ own predictions), and report a user study with 12 outside participants (mean System Usability Scale score 81.2). MARSAD’s checks caught all 14 with no false alarm on four valid controls; a conventional pandas and scikit-learn notebook with standard join checks let 6 of the 10 faults that applied to it pass without warning; a hardened notebook caught all 14, at the cost of 28 extra lines of checks that MARSAD performs and records by default. We report what is not yet built and what was not measured. A demo is at https://app.marsadlab.com/demo/; the verifier, the fault experiment and both notebooks are at https://github.com/wajdiz/marsad-verifier.

## 1 Introduction

Researchers in Arabic NLP and computational social science often combine a spreadsheet, an annotation tool and a notebook. Each tool can be sound on its own while the study as a whole is not. Two prediction files exported at different times, a gold label corrected after the results table was written, or a re-export that silently normalised the letter hamza are all errors that produce a plausible table and no error message. Reproducibility studies in NLP report that such problems are common and hard to detect after the fact (Belz et al., 2021), and reporting checklists ask authors to describe the data and runs behind every number (Dodge et al., 2019; Pineau et al., 2021).

MARSAD started as a tool for real-time social media analysis (Biswas et al., 2025). This paper presents its current form: a workbench in which the corpus, the labels and the experiments refer to each other by identifiers and hashes, so that a reported number can be traced back and replayed. Our contributions are:

1. An integrated multilingual system, with an Arabic and English interface and Arabic-specific tools, covering corpus discovery, analysis, annotation and benchmarking, with every analysis stating its method and limits (Section 3).

2. A traceability layer: run records, label revision history with replay of any past state, and an offline verifier that needs no MARSAD code (Section 4).

3. An evaluation that goes beyond software tests: agreement with independent reference implementations, and a fault-injection comparison with a conventional notebook workflow, with every number generated from stored observations, and a user study with 12 outside participants (Section 5).

## 2 Related Work

Annotation platforms such as brat (Stenetorp et al., 2012) and INCEpTION (Klie et al., 2018) support rich labelling, and Eckart de Castilho et al. (2024) describe how INCEpTION fits into larger annotation processes through APIs and editor plugins. MARSAD’s annotation module is simpler than INCEpTION for span-level linguistic work. Its focus is different: the labels live in the same system as the corpus statistics and the classifiers, so a change in one is visible in the others. Arabic toolkits such as CAMeL Tools (Obeid et al., 2020) provide morphology and dialect processing as a library; MARSAD uses such components behind an interface for researchers who do not program. Work on reproducibility (Dodge et al., 2019; Belz et al., 2021; Pineau et al., 2021) defines what should be reported; MARSAD records most of it automatically and lets a reported table be recomputed from its sources.

Experiment trackers such as MLflow (Zaharia et al., 2018) and Weights & Biases (Biewald, 2020) log parameters and metrics, and DVC (Iterative, 2024) versions data files with hashes. They record what a run produced but leave it to the researcher to connect labels, annotation history and the reported table. Social media research tools such as Communalytic (Gruzd and Mai, 2024) and NodeXL (Smith et al., 2009) combine data collection with network, sentiment and toxicity analysis, and commercial monitoring dashboards report volumes and sentiment; neither links the reported numbers to labelled data and model runs. Annotation tools such as Label Studio (Tkachenko et al., 2020), doccano (Nakayama et al., 2018), Argilla (Argilla, 2024) and Prodigy (Montani and Honnibal, 2018) export labels to such pipelines but do not keep the link once the labels leave the tool. MARSAD keeps corpus, labels, label history and runs in one database, so the link is part of the record rather than a convention. Table 1 lists the documented features of these tools.

### *What is new.*

The earlier MARSAD paper (Biswas et al., 2025) described data collection and dashboards. Everything in Sections 4 and 5 is new: Bench, label history with replay, run records, the offline verifier and the evaluation.

*Table 1: Documented features, from each tool’s own documentation or papers (December 2026): INCEpTION (Klie et al., 2018), Label Studio’s open-source edition (Tkachenko et al., 2020), doccano (Nakayama et al., 2018), Communalytic (Gruzd and Mai, 2024), NodeXL Pro (Smith et al., 2009), MLflow (Zaharia et al., 2018) and DVC (Iterative, 2024). Columns: collect social data; text analyses; network analysis; annotate with agreement statistics; train and compare models; label history with replay; run records with hashes; offline verifier. A dash means we found no such feature documented, not that it cannot be built with the tool or its plugins. Label Studio offers agreement statistics in its paid edition only. INCEpTION records annotation events in a log; we found no documented way to replay all labels as they stood at a past moment, so we mark it partial.*

| | Collect | Text | Network | Annotate | Train | History | Records | Verifier |
|---|---|---|---|---|---|---|---|---|
| INCEpTION | – | – | – | √ | – | partial | – | – |
| Label Studio | – | – | – | paid | – | – | – | – |
| doccano | – | – | – | – | – | – | – | – |
| Communalytic | √ | √ | √ | – | – | – | – | – |
| NodeXL Pro | √ | √ | √ | – | – | – | – | – |
| MLflow | – | – | – | – | – | – | √ | – |
| DVC | – | – | – | – | – | – | √ | – |
| MARSAD | √ | √ | √ | √ | √ | √ | √ | √ |

## 3 System Overview

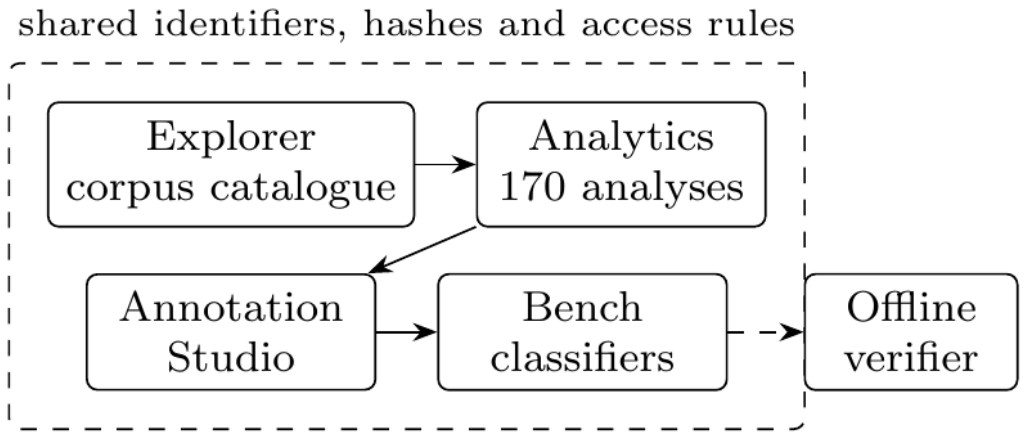

*Figure 1: MARSAD’s modules. Solid arrows are links implemented in the system; the verifier (dashed) runs outside it, on exported snapshots.*

MARSAD is a set of web applications that share one login, one database and one server (Figure 1). The interface is available in Arabic (right to left) and English.

*Explorer.*

A catalogue of prepared corpora with exact counts by platform, year and language. Counts from 1 to 9 are suppressed, and no author name, link or post identifier is stored in the catalogue.

*Analytics.*

170 analyses in 11 groups (for example activity over time, accounts, words, topics, framing, spread, dialects). They run in the user’s browser on a Python engine compiled to WebAssembly, so uploaded files are not sent to the server. Every result states how it was computed and its limits, and every number links back to the posts behind it. Each post receives a language label with a confidence score and a mixed-language flag.

*Annotation Studio.*

Projects with single- and multi-label tasks, spans and conditional questions, gold items, an optional machine first pass reviewed by people, Cohen’s kappa (Cohen, 1960) and Krippendorff’s alpha (Krippendorff, 2004), adjudication and quality audits. Every change to a label is kept with its time, so the labels of any past moment can be replayed.

*Bench.*

Classifier comparison from TF-IDF baselines to transformer encoders, with holdout, cross-validation, group-disjoint, temporal and given splits; bootstrap intervals, McNemar tests with Holm correction (Holm, 1979) for exploratory comparisons and one pre-declared confirmatory comparison; results by slice; and near-duplicate detection. Each run carries a record with hashes of its data, test items and settings. GPU runs are exported as sealed packages and their scores are recomputed from the predictions on import.

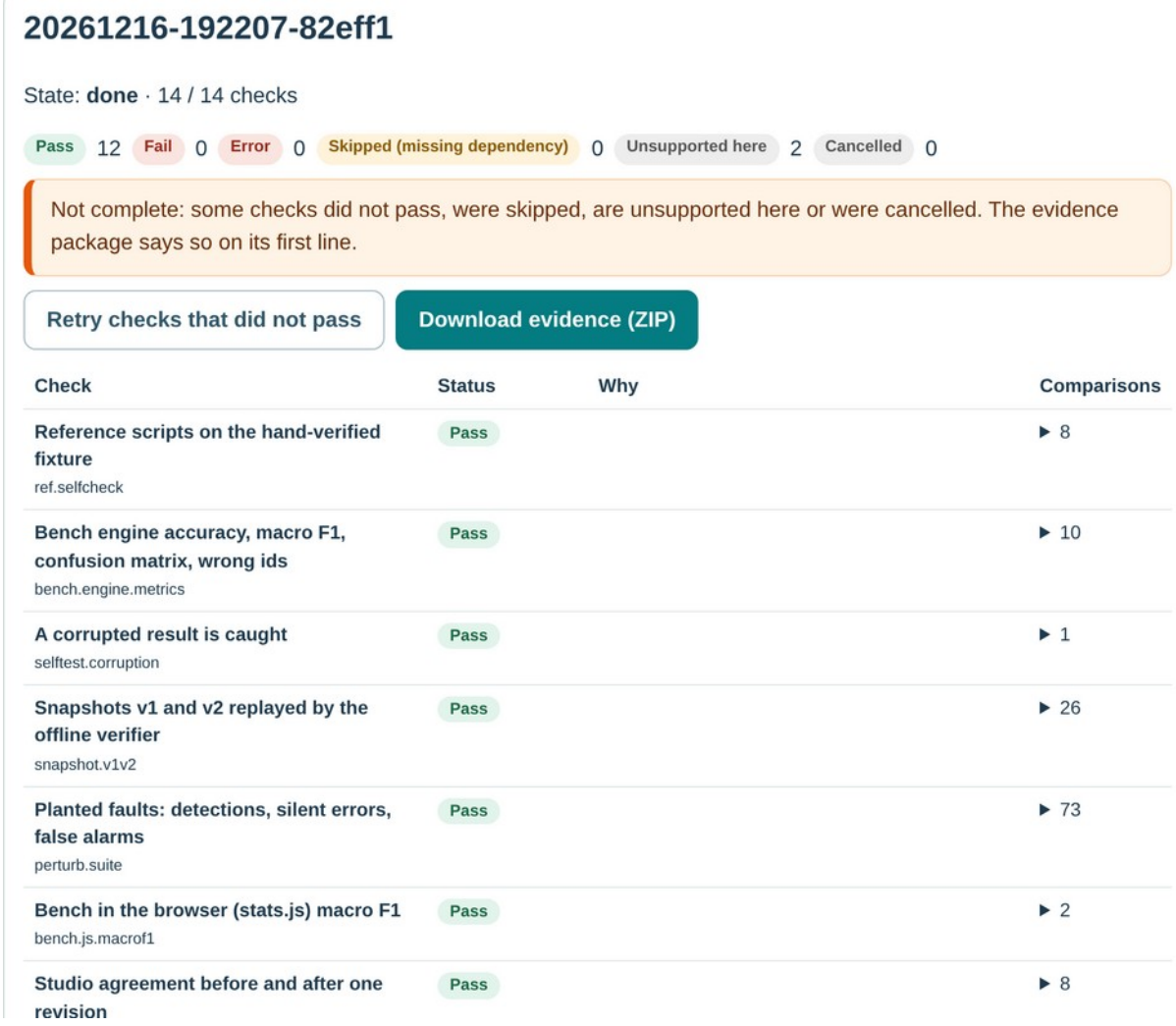

*Figure 2: The Validate page after a full run: each check, its status and the number of stored comparisons behind it. Checks that cannot run on this machine are shown as unsupported, never as passed. The same run produces the evidence archive described in Section 5.*

# 4 Traceability and Replay

The central question is whether a researcher can still trust a results table after the labels change. MARSAD answers it with three mechanisms.

*Snapshots.*

A snapshot is a manifest that names the label file, the prediction files, the class schema and the SHA-256 hash of each file, plus a fingerprint of the original texts. A prediction file states the snapshot it was made for.

*Label history.*

Studio writes every label version to a history table through a database trigger. A replay function returns the labels as they were at a given time, so an earlier snapshot can be rebuilt after later corrections.

*Offline verifier.*

The verifier checks reported results, not training: it recomputes scores from stored labels and predictions and does not re-run a model. It is a single Python file using only the standard library, with no import from MARSAD and no server. Given a snapshot folder it recomputes accuracy, macro F1 with per-class counts, and the identifiers of wrong items, using exact fractions. It refuses to score, and exits with an error, when a hash does not match, an identifier is missing, repeated or unknown, a label is outside the schema, the predictions belong to another snapshot, a reported or rounded value does not follow from the data, or the texts differ from the source fingerprint without a recorded transformation.

Table 2 shows the test case. Snapshot v2 changes the gold label of item 2 from 0 to 1. This change was made only for testing; it contradicts the meaning of the Arabic word (*sayyi’*, “bad”) and is not a real correction. With predictions fixed, the ranking of the two models reverses. Both snapshots replay to the exact values in Table 2, and v1 is unchanged after v2 exists.

*Table 2: Replay of two snapshots of a four-item bilingual fixture (two Arabic, two English items). Values are exact; the v2 label change is a contrived test case.*

| Snapshot | Model | Accuracy | Macro F1 | Wrong ids |
| --- | --- | --- | --- | --- |
| v1 | A | 3/4 | 11/15 | 2 |
| v1 | B | 1 | 1 | none |
| v2 | A | 1 | 1 | none |
| v2 | B | 3/4 | 11/15 | 2 |

# 5 Evaluation

All numbers in this section come from one stored validation run (MARSAD Validate, publication level), which keeps a frozen manifest of the commit, environment and fixture hashes, every expected and observed value, and checksums. The run is described with its limits in the Limitations section.

## *Correctness against independent references.*

Reference scripts written with the Python standard library, importing no MARSAD code, recompute the same quantities with fixed rules for class order, missing values (kept as their own value) and zero division (F1 of 0). Integer results must match exactly and metrics within an absolute tolerance of $10^{-6}$. On the fixture of Table 2, Bench’s server engine (built on scikit-learn, (Pedregosa et al., 2011)) and its browser statistics agree with the reference on accuracy, macro F1, confusion matrices and wrong-item identifiers. Studio’s kappa and alpha agree with the reference before and after a label revision. Analytics’ post counts, counts and likes per day and per account, and shares of posts match values counted by hand on a 12-post bilingual fixture, and the language label of all 12 sentences is correct. Every run also corrupts one result on purpose and confirms that the check fails.

## *Planted faults.*

We applied 14 faults to clean copies of snapshot v1, each from a fresh copy, including two combinations, and wrote down the expected outcome before each run (Table 3). Four valid changes served as controls: unchanged data, shuffled prediction rows, snapshot v2, and an Arabic normalisation recorded in the manifest. The comparison system is a conventional notebook as a careful researcher would write it, which we implemented and release with the verifier so that readers can judge it: pandas with a one-to-one join on the identifier, a check that every label has a prediction, and scikit-learn metrics. It makes its own table, so four faults that concern a reported table do not apply to it.

*Table 3: Planted faults. A silent error is a wrong or changed result produced without any warning. Faults: missing, repeated and unknown identifiers; class encoding changed; labels reversed; Arabic text normalised (with and without a regenerated manifest); predictions from another snapshot; wrong rounding; edited table (with and without a regenerated manifest); edited gold label; two combinations.*

| | MARSAD | Notebook | Hardened |
| --- | --- | --- | --- |
| Faults caught | 14/14 | 4/10 | 14/14 |
| Silent errors | 0/14 | 6/10 | 0/14 |
| Not applicable | 0 | 4 | 0 |
| False alarms (controls) | 0/4 | 0/4 | 0/4 |

The notebook caught missing, repeated and unknown identifiers. It produced a result without warning for a changed class encoding, reversed labels, predictions from another snapshot, an edited gold label and both Arabic normalisations. These are injected faults on a small fixture: the comparison shows which kinds of error each workflow can detect, not how often such errors occur in practice. Three further cases (a changed filter with a cached score, character offsets after normalisation, and revoked access) are not handled by the verifier and are reported as unsupported. We then hardened the notebook with 28 more lines (hash checks, a snapshot field, a schema check, a rounding check and a text fingerprint). It caught all 14 faults with no false alarm. The checks themselves are not new; the point is that MARSAD runs them and stores their outcome for every run, while in a notebook each researcher has to write and maintain them.

### *Real data.*

The fixture shows that numbers are computed correctly. To test the same checks at a realistic size, we ran Bench on two public corpora: ASTD, 10,001 Arabic tweets in four classes (Nabil et al., 2015), and a seeded sample of 19,970 English sentences from SST-2 (Socher et al., 2013). Six TF-IDF classifiers were trained by Bench’s own engine on an 80/20 split (Arabic letters normalised for ASTD, balanced class weights). The best macro F1 was 0.450 (95% CI 0.422–0.477, logistic regression) on ASTD and 0.886 (0.876–0.896, linear SVM) on SST-2, against majority baselines of 0.200 and 0.360. Two smaller three-class tweet sets from a multilingual sentiment benchmark (Barbieri et al., 2022) added French (1,839 tweets) and romanised, code-mixed Hindi (1,837 after Bench refused two copies of one tweet with conflicting labels). Multilingual MiniLM reached 0.635 (0.586–0.683) on French; on Hindi no model did better than 0.347 (0.299–0.396), close to the 0.333 of guessing, which we report as a negative result. These are plain baselines, not state of the art; they serve as real predictions for the checks below. Bench also has transformer encoders. On stratified 3,000-post samples (the server’s limit for embedding models), frozen AraBERT (Antoun et al., 2020) embeddings with logistic regression reached 0.466 (0.420–0.511) on ASTD, against 0.383 for TF-IDF logistic regression on the same split; multilingual MiniLM (Reimers and Gurevych, 2020) reached 0.851 (0.821–0.880) on SST-2, against 0.803. Embedding 3,000 posts took 270 s with AraBERT and 80 s with MiniLM on 2 CPUs. Fine-tuning runs on Northwestern’s GPU cluster through sealed packages and was not part of this evaluation.

From each held-out set (2,001, 3,994, 368 and 368 items) we built a snapshot with all the models’ predictions and applied 14 fault types with 10 random seeds each, now drawn on real rows: for example 1 to 5 missing predictions, two classes swapped, identifiers shifted so predictions join the wrong items, 1 to 20 texts normalised, and gold labels corrected after the table was written. Four kinds of valid change (clean, shuffled rows, a recorded normalisation, a new snapshot with its own table) served as controls, also 10 times each. Over the four languages, the verifier and the hardened notebook detected all 560 faults with no false alarm in 160 controls. The basic notebook detected 120, passed 280 without warning, and 160 concerned a reported table it does not read.

*Table 4: Gold-label corrections on real test sets: share of 1,000 random draws (%) in which a reported value changes at three decimals, and in which the best of six models changes. The verifier flagged the old table in all 50 checked draws per setting.*

| | Corrected | 0.5% | 1% | 2% | 5% |
|---|---|---|---|---|---|
| ASTD | table changed | 99.9 | 100 | 100 | 100 |
| | best model changed | 0 | 0 | 0 | 1.0 |
| | median max $\lvert\Delta F1\rvert$ | .003 | .005 | .010 | .023 |
| SST-2 | table changed | 100 | 100 | 100 | 100 |
| | best model changed | 0 | 0.3 | 3.4 | 10.7 |
| | median max $\lvert\Delta F1\rvert$ | .004 | .008 | .016 | .039 |

How much does a small correction matter? We corrected a random 0.5 to 5% of test labels 1,000 times per setting and recomputed the six models’ scores (Table 4). Correcting 0.5% of labels changed at least one reported value in 999 of 1,000 draws on ASTD and in all draws on SST-2, so an old table is almost always out of date. Rankings were more stable: on SST-2, where the top two models differ by 0.001, the best model changed in 3.4% of draws at 2% and in 10.7% at 5%; on ASTD it changed only at 5%. The corrections are random, while real corrections are not, so these rates show how fragile a table is, not how often conclusions change in practice.

On SST-2 rows repeated with new identifiers, the verifier checked 100,000 items (10 MB) in 1.2 s and 1,000,000 items (103 MB, two models) in 18.5 s with a peak of 1.2 GB of memory, on 2 CPUs. The basic and hardened notebooks took 2.4 and 2.6 s at 100,000 and 21.5 and 23.7 s at 1,000,000.

### *Multilingual text handling.*

Short texts in Arabic, English, French, Spanish, Amharic, Urdu, Hindi and Chinese, and a file with Arabic diacritics, mixed Arabic and English, emoji, combining marks, a right-to-left mark, quoted line breaks, empty rows and a duplicate identifier, all pass through MARSAD’s file reader unchanged byte for byte; empty rows are dropped and counted, and duplicate identifiers are kept for the user to resolve. This shows that text is preserved, not that any language is processed well. Table 5 separates the levels of support we have evidence for.

*Table 5: Evidence per language: the best macro F1 on each real test set. “Import” means text survives import and export unchanged. The file reader, snapshots, verifier, agreement statistics and TF-IDF models do not depend on the language; MiniLM and the other multilingual models cover many languages; Arabic letter normalisation, AraBERT, dialect identification and the Arabic interface are Arabic-specific. Linguistic quality of preprocessing was not measured for any language.*

| Language | UI | Import | Real-data F1 |
| --- | --- | --- | --- |
| Arabic | yes | tested | ASTD .466 |
| English | yes | tested | SST-2 .886 |
| French | no | tested | tweets .635 |
| Hindi (roman.) | no | tested | tweets .347 |
| es, am, ur, zh | no | tested | not tested |

### *Regression tests.*

The run includes MARSAD’s own test suites: 937 tests passed and none failed; 77 were skipped because a dependency was missing on the test machine, and are not counted as passes. Browser tests covering Explorer, Studio, Bench and the GPU export and import path passed with fixture data; no live model inference was involved.

### *User study.*

Twelve people from outside the MARSAD lab, recruited through our colleagues’ professional networks by email and through social media posts, did three tasks and then filled in a short questionnaire: find a corpus in Explorer and open its analysis (A), label ten items in Studio and read the agreement (B), and train a classifier in Bench and download the results (C). They were seven women and five men: five faculty or researchers, two research assistants, two from industry, a postdoc, a PhD student and an undergraduate, from computer science and NLP (5), communication and media (3), linguistics (2), psychology and the humanities. Seven had no or only basic programming skills, and four did not read Arabic. All twelve finished tasks A and B without help. For task C, eight finished alone, three with help, and one did not finish. The mean System Usability Scale score (Brooke, 1996) was 81.2 (SD 9.9, range 70 to 100, median 81.25). Task C, the one that needs choices about models and evaluation, is where people needed help.

# 6 Demonstration

The demonstration follows one study. A researcher (1) selects a bilingual sample and looks at its distribution in Analytics; (2) labels items in Studio with a colleague and checks agreement; (3) compares two classifiers in Bench and opens model A’s macro F1 with its per-class counts and the wrong item; (4) restores a seeded transcription error in a gold label, which creates a new snapshot; (5) compares the two snapshots and sees the model ranking reverse; and (6) replays both with the offline verifier in a fresh folder, then edits one file and watches the verifier refuse it.

# 7 Conclusion

MARSAD brings the steps of a text study into one system, for Arabic, English and other languages, and keeps the links between them. Its traceability layer and verifier caught every planted fault in our evaluation, including faults a careful notebook passed silently, while the limits of that evidence are stated with it. Twelve outside users rated the system at a mean usability score of 81.2; all finished the Explorer and Studio tasks, and 11 of 12 the Bench task. Next steps are a resettable guest instance, evaluation on licensed corpora with real model predictions, and a larger user study with timed tasks.

# Limitations

The correctness results use small hand-made fixtures, and the real-data runs use two public corpora, TF-IDF classifiers and frozen transformer embeddings on 3,000-post samples; fine-tuned transformers were not evaluated. The planted faults and label corrections are synthetic, so detection rates say what the checks can catch, not how often such errors occur. The notebook baseline is our own implementation of a careful workflow, not an evaluation of INCEpTION or any other tool, and it runs on the same planted faults only. The user study is small (12 people, a convenience sample reached through professional networks and social media), relies on self-reported task completion and a single questionnaire, and did not time the tasks or compare MARSAD with another workflow; clicks and tool switches were not measured. The verifier does not cover cached results after a filter change, character offsets after normalisation, or access revocation. Language identification was checked on full sentences; in testing, a four-word English post was left undetermined. MARSAD’s analyses describe the data they are given and inherit its biases; results on social media text should not be read as representative of a population.

# Ethics Statement

Annotation work in MARSAD runs under an institutional review board exemption from Hamad Bin Khalifa University. The user study was approved by an institutional review board; participants gave no name or email, and answers are stored under participant codes. Annotator profiles are stored under anonymous identifiers, and project owners see totals only. Analyses of uploaded files run in the user’s browser. Corpus statistics shown in Explorer suppress counts below 10 and store no author names, links or post identifiers. Accounts are for adults and for non-commercial research. The public corpora in Section 5 (ASTD, SST-2 and the XLM-T tweets) were used only to compute the reported scores and are not redistributed; the released verifier contains only the made-up four-item fixture. Machine labels in Studio are shown as suggestions and are reviewed by people.

# Acknowledgments

This work was supported by the Qatar Research, Development and Innovation Council (QRDI), grant NPRP14C-0916-210015. The statements made herein are solely the responsibility of the authors.